\documentclass[runningheads]{llncs}

\usepackage[T1]{fontenc}
\usepackage{lmodern}
\usepackage{microtype}
\usepackage{amsmath,amssymb,mathtools}
\usepackage{booktabs}
\usepackage{graphicx}
\usepackage{subcaption}
\usepackage{multirow}
\usepackage{pifont}
\usepackage{algorithm}
\usepackage{algpseudocode}
\usepackage{tikz}
\usetikzlibrary{arrows.meta,positioning,calc,fit,backgrounds,decorations.pathreplacing}
\usepackage[numbers,sort&compress]{natbib}
\usepackage{hyperref}
\usepackage{color}

\newcommand{\MVC}{\mathrm{MVC}}
\newcommand{\pre}{\mathrm{pre}}
\newcommand{\post}{\mathrm{post}}
\newcommand{\R}{\mathbb{R}}
\newcommand{\PBN}{PBN}

\usepackage{newtxtext}       %
\usepackage[varvw]{newtxmath}       

\begin{document}
\title{Boundary-Conditioned Learning of Muscle Capacity Dynamics from Sparse MVC Measurements and sEMG:\\
	A Pontryagin Boundary-Value Network for Predicting Post-Activity Maximal Voluntary Contraction}
%
%
%
%
\author{Sheikh Waqas Akhtar}
\institute{Université Paris-Est Créteil, France \\ \email{sheikh-waqas.akhtar@u-pec.fr}\\ }
\maketitle              
\begin{abstract}
Maximal voluntary contraction (MVC) is a direct reference for muscle force capacity, but it is usually measured only before and after a fatiguing activity. Continuous surface electromyography (sEMG) and force signals provide information during the activity, yet neither is a calibrated measure of remaining capacity. We formulate post-activity MVC prediction as learning a latent capacity trajectory constrained by sparse MVC measurements. During training, the pre- and post-activity MVC boundaries, their associated sEMG summaries, and signals recorded during the activity are available; at inference, only the pre-activity boundary and activity signals are used. We introduce a Pontryagin boundary-value network (PBN) that embeds a minimum-energy two-point control problem into the training objective. Its optimal corrective term is obtained in closed form through a controllability Gramian, avoiding iterative shooting. At test time, the terminal boundary is free, the transversality condition sets the corrective term to zero, and prediction proceeds using only available pre-activity and activity information. On the Oxford motor-fatigue dataset (30 participants, 90 handgrip-fatigue trials at 5, 50 and 75\% MVC), participant-held-out evaluation gives 13.44 \% normalised MAE, compared with 14.36 \% for an intensity-conditioned mean and 16.2--19.1 \% for an analytical muscle fatigue \& recovery model (3CC) and neural sequence baselines. The margin over the intensity baseline is small and statistically uncertain, while ablations indicate that most gains arise from the intensity-anchored, low-parameter dynamics rather than demonstrably from the boundary terms. Thus, sEMG and load are best viewed as guides to capacity dynamics, not direct capacity measurements.
\end{abstract}
%
%
%
\section{Introduction}
Knowing how much force a muscle can still produce---its \emph{force-generating capacity}---is important in ergonomics,
sport, rehabilitation and assistive robotics. Researchers have assessed related aspects of human effort and fatigue using
several complementary measurements. Maximal voluntary contraction (MVC) and evoked force or twitch responses provide
relatively direct measures of force-generating ability, while task force, torque, power and endurance time quantify the
ability to sustain an external demand~\cite{enoka2008,gandevia2001,vollestad1997}. Perceived-exertion scales describe the
participant's subjective effort, and physiological measures such as heart rate and sEMG provide continuous indicators
of internal load or neuromuscular activation. These quantities are related, but they are not interchangeable: perceived
effort is subjective, task output depends on the imposed demand, and sEMG primarily reflects electrical activation rather
than the force capacity that remains available.

In particular, sEMG amplitude and spectral features have been used to monitor fatigue and to estimate muscle activation
or force~\cite{cifrek2009,gonzalezizal2012,staudenmann2010}. However, their interpretation depends on electrode
configuration, normalization reference, muscle geometry, contraction mode, muscle length and velocity; fatigue itself
can alter the relationship between activation and force~\cite{deluca1997,halaki2012,besomi2020,dick2024cede}.
Amplitude may rise, remain stable or fall during a fatiguing task as recruitment and firing strategies change
~\cite{lind1979,moritani1986,bigland1986}. Thus, even MVC-normalized sEMG is not a direct or universally calibrated
measure of remaining capacity. The MVC reference is also precisely the measurement that is often unavailable during
the activity.

Analytical fatigue models offer another route. Compartment models, including the three-compartment controller (3CC),
represent transitions between resting, active and fatigued muscle states through fatigue and recovery rates
~\cite{xia2008,freylaw2012,looft2018}. They provide interpretable capacity-related dynamics, but predictions depend on
model structure, task-demand assumptions and parameter calibration; population parameters may not capture individual
responses, and conventional formulations do not necessarily exploit the subject's continuous sEMG and sparse MVC
boundaries together. Data-driven methods---from regression and multilayer perceptrons to recurrent networks,
temporal convolutions, attention models and selective state-space models---can learn mappings from physiological
time-series to fatigue or performance outcomes~\cite{hochreiter1997,bai2018tcn,vaswani2017,gu2023mamba}. Yet these
methods commonly require sufficient labelled examples and can conflate task intensity, activation and capacity when
the target is represented by only a small number of endpoint measurements.

This creates a specific prediction problem: in many protocols, MVC is measured before and after an activity but not
during it. For example, the Oxford handgrip dataset used here contains three pre-task contractions and one post-task
contraction around a nine-minute fatiguing task, leaving the capacity trajectory unobserved throughout the activity
~\cite{knorz2025handgrip}. A model must therefore predict the post-activity MVC from the initial MVC and signals recorded
during the task, without access to the post-activity measurement at inference. The single endpoint label per trial also
limits the amount of supervision available to high-capacity sequence models.

We address this problem by representing relative muscle capacity as a latent trajectory anchored by the pre-activity
MVC and, during training only, constrained by the post-activity MVC. A learned signal-driven dynamical model describes
the trajectory between these boundaries. We use a minimum-energy two-point boundary-value formulation to quantify the
smallest virtual correction needed for the learned free trajectory to meet the observed training endpoint. The correction
is an auxiliary mathematical quantity for training and trajectory analysis, not a physical input applied to the muscle.
At inference, the endpoint is unknown; the free-terminal transversality condition therefore removes this correction, and
the model predicts from the pre-activity boundary and activity signals alone.

The contributions are:
\begin{enumerate}
	\item We formulate post-activity MVC prediction as boundary-conditioned learning of a latent capacity trajectory,
	with an explicit distinction between training-time endpoint supervision and leakage-free inference.
	\item We derive a Pontryagin boundary-value network (\PBN{}) in which the minimum-energy endpoint correction and
	costate are available in closed form through a controllability Gramian, avoiding an iterative shooting procedure.
	\item We use post-activity sEMG as a training-only auxiliary observation associated with the endpoint, while ensuring
	that neither it nor the post-activity MVC is accessed by the test-time prediction path.
	\item We evaluate the approach on the Oxford motor-fatigue dataset~\cite{knorz2025data}, using participant-held-out
	cross-validation, an intensity-conditioned mean, an analytical population compartment-model (3CC) baseline and neural network
	baselines (MLP, LSTM, TCN, Transformer), alongside ablations and participant-level statistical analysis.
\end{enumerate}

\section{Related work}
\paragraph{Measurements of muscle effort, fatigue and capacity.}
Human effort and fatigue have been assessed through task performance (force, torque, power and endurance), maximal or evoked contractions, perceived exertion, and physiological signals. MVC decline provides an operational indicator of force-capacity loss, while task output and endurance characterize performance under a specified demand~\cite{vollestad1997,enoka2008,gandevia2001}. Perceived exertion is subjective; sEMG amplitude and spectral features are widely used to monitor fatigue or estimate activation, force and power loss~\cite{cifrek2009,gonzalezizal2012}. However, EMG-based force estimation is application-dependent and affected by muscle state and biomechanical factors, so normalized amplitude is not a universal measure of force or remaining capacity~\cite{staudenmann2010,besomi2020,dick2024cede}. These measures therefore do not directly address post-activity MVC prediction from a pre-activity MVC and within-task signals alone.

\paragraph{Analytical models of fatigue and capacity.}
Mechanistic and phenomenological models describe fatigue and recovery using differential equations. The three-compartment controller (3CC) models transitions among resting, active and fatigued muscle states through recruitment, fatigue and recovery rates~\cite{xia2008,freylaw2012}; related models predict endurance time and torque decline during sustained or intermittent tasks~\cite{looft2018}. Their interpretable dynamics support trajectory prediction under specified loading, but results depend on model structure and calibration, and population rates may not capture individual responses. Standard compartment models also do not inherently fuse sparse MVC boundaries with continuous sEMG and force in a leakage-controlled endpoint predictor. We therefore use population 3CC as an analytical baseline.

\paragraph{Data-driven estimation from physiological time series.}
Data-driven methods map physiological and wearable signals to fatigue, effort or performance. Classical pipelines combine RMS or integrated EMG, spectral features and temporal trends with regression, discriminant analysis or support-vector machines. Neural architectures include multilayer perceptrons, LSTMs, temporal convolutional networks, Transformers and selective state-space models, which capture feature-level nonlinearities and temporal dependencies~\cite{hochreiter1997,bai2018tcn,vaswani2017,gu2023mamba}. Yet endpoint-only labels provide little supervision for the capacity trajectory during activity, and unconstrained models may exploit protocol or intensity correlations rather than learn capacity dynamics. Our sequence baselines assess the value of temporal representation learning in this sparse-label setting.

\paragraph{Optimal control, differentiable dynamics and Pontryagin networks.}
Neural ODEs and physics-informed neural networks incorporate differential-equation structure into learning~\cite{chen2018neuralode,raissi2019pinn}; Pontryagin Differentiable Programming differentiates through optimality conditions in control problems~\cite{jin2020pdp}. The solver-oriented \emph{Pontryagin Neural Network} (PoNN), by contrast, represents state and costate functions satisfying an optimal-control two-point boundary-value problem, often using Theory of Functional Connections constraints and extreme-learning-style training~\cite{dambrosio2021ponn,mortari2017tfc,huang2006elm,schiassi2020xtfc}, with extensions to integral quadratic costs~\cite{schiassi2024ponn}. Our PBN is neither a PoNN solver nor a competing solution to the same task: it learns signal-conditioned capacity dynamics and uses Pontryagin's minimum principle to derive a closed-form, minimum-energy virtual correction between the learned free trajectory and the observed training endpoint. This correction supplies a differentiable boundary penalty, is not a physical control input, and vanishes at inference when the terminal boundary is free. The similarity is therefore limited to the use of Pontryagin's principle and the name; their objectives and computational roles differ.

\section{Proposed method}
\label{sec:method}

\subsection{Capacity as a boundary-conditioned trajectory}
Let $s(t)=\MVC(t)/\MVC_\pre$ denote relative capacity, with $s(0)=1$ by definition and $s(T)=r$. Time is expressed in units
of $T_0=600$\,s, $\tau=t/T_0$. The activity (including the delay between the last task contraction and the post-activity MVC)
is divided into $K$ tokens of duration $\Delta_k$ seconds, with $\tau_k=\Delta_k/T_0$ and $T_\tau=\sum_k\tau_k$.

\paragraph{Reference path and deviation.} Let $a_\ell$ be a per-intensity anchor (Section~\ref{sec:impl}); it is the
median training ratio of intensity class $\ell$ plus a small learned offset. The reference path is the straight line
$s_{\rm ref}(\tau)=1+(a_\ell-1)\,\tau/T_\tau$, and
\begin{equation}
	s(\tau)=s_{\rm ref}(\tau)+e(\tau),\qquad e(0)=0 .
\end{equation}
The anchor ensures that an untrained network predicts the intensity-conditioned mean; every departure from this strong,
cheap baseline has to be learned from the signals.

\paragraph{Signal-driven dynamics.} The deviation obeys a stable linear equation driven by a learned, signal-dependent
term and a control $u$:
\begin{equation}
	\dot e(\tau)=-\kappa\,e(\tau)+g_\theta\big(x(\tau),y^{\pre}\big)+u(\tau),\qquad \kappa=T_0/\tau_{\rm mem}>0 ,
	\label{eq:dyn}
\end{equation}
where $\tau_{\rm mem}$ is a memory time constant (a hyper-parameter chosen from $\{120,300,600\}$\,s). The drift $g_\theta$
is a one-hidden-layer tanh network that receives the token features $x_k$ (sEMG relative to the pre-MVC and to the task
start, force, duty, planned intensity, phase) and the pre-activity boundary features $y^\pre$ (Section~\ref{sec:impl}).
Its output layer is initialised at zero.

\subsection{Two-point optimal control and Pontryagin's principle}
Given $g_\theta$, the free (uncontrolled, $u\equiv0$) solution $e_{\rm f}(\tau)$ generally does \emph{not} reach the
measured end boundary $e(T_\tau)=r-a_\ell$. We close the gap with the smallest control effort:
\begin{equation}
	\min_{u}\; J[u]=\tfrac12\int_0^{T_\tau}u(\tau)^2\,d\tau\quad\text{s.t. \eqref{eq:dyn},}\quad e(0)=0,\; e(T_\tau)=r-a_\ell .
	\label{eq:bvp}
\end{equation}
Here, $u(\tau)$ is a \emph{virtual corrective term} introduced solely to close the gap between the learned free
trajectory and the observed training endpoint; it is not a control signal in the physical or actuation sense and is
never applied to the participant or muscle. The Hamiltonian is $H=\tfrac12u^2+\lambda\,(-\kappa e+g_\theta+u)$. Pontryagin's minimum principle gives
\begin{equation}
	\frac{\partial H}{\partial u}=0\;\Rightarrow\;u^\star=-\lambda,\qquad
	\dot\lambda=-\frac{\partial H}{\partial e}=\kappa\lambda\;\Rightarrow\;\lambda(\tau)=\lambda(T_\tau)\,e^{-\kappa(T_\tau-\tau)} .
	\label{eq:pmp}
\end{equation}
The state equation and the costate equation are linked through the two boundary conditions: this is a genuine two-point BVP,
in which $e(0)$ and $e(T_\tau)$ are both prescribed and $\lambda(T_\tau)$ is the unknown.

\begin{proposition}[Closed-form boundary control]
	\label{prop:bvp}
	Let $\mathrm{gap}=r-\hat s_T$ be the difference between the measured end boundary and the free-end prediction
	$\hat s_T=a_\ell+e_{\rm f}(T_\tau)$, and let
	\begin{equation}
		G=\int_0^{T_\tau}e^{-2\kappa(T_\tau-\tau)}\,d\tau=\frac{1-e^{-2\kappa T_\tau}}{2\kappa}
	\end{equation}
	be the controllability Gramian of~\eqref{eq:dyn}. Then the unique optimal control and its cost are
	\begin{equation}
		u^\star(\tau)=\frac{\mathrm{gap}}{G}\,e^{-\kappa(T_\tau-\tau)},\qquad \lambda(T_\tau)=-\frac{\mathrm{gap}}{G},\qquad
		J^\star=\frac{\mathrm{gap}^2}{2G}.
		\label{eq:sol}
	\end{equation}
\end{proposition}
\begin{proof}
	The map $u\mapsto e(T_\tau)$ is affine: $e(T_\tau)=e_{\rm f}(T_\tau)+\int_0^{T_\tau}e^{-\kappa(T_\tau-\tau)}u\,d\tau$,
	because $g_\theta$ does not depend on $e$. By~\eqref{eq:pmp}, $u^\star=-\lambda(T_\tau)e^{-\kappa(T_\tau-\tau)}$.
	Substituting gives $e(T_\tau)-e_{\rm f}(T_\tau)=-\lambda(T_\tau)G=\mathrm{gap}$, hence~\eqref{eq:sol}; the cost follows from
	$\tfrac12\int u^{\star2}=\tfrac12\,\mathrm{gap}^2\,G/G^2$. Convexity of $J$ on an affine constraint gives uniqueness.
\end{proof}
For the piecewise-constant discretisation actually used (tokens $k=1,\dots,K$), define
\begin{equation}
	\varphi_k=e^{-\kappa\tau_k},\quad B_k=\frac{1-\varphi_k}{\kappa},\quad
	e_{k+1}=\varphi_k e_k+B_k\,(g_k+u_k),\quad
	c_k=B_k\prod_{j>k}\varphi_j .
	\label{eq:disc}
\end{equation}
Minimising $\tfrac12\sum_k\tau_ku_k^2$ subject to $\sum_kc_ku_k=\mathrm{gap}$ gives, exactly,
\begin{equation}
	u_k^\star=\frac{\mathrm{gap}}{G_d}\,\frac{c_k}{\tau_k},\qquad G_d=\sum_k\frac{c_k^2}{\tau_k},\qquad
	J^\star=\frac{\mathrm{gap}^2}{2G_d}.
	\label{eq:disc-sol}
\end{equation}
Tokens with $\tau_k=0$ (padding) have $\varphi_k=1$, $B_k=0$ and are skipped. The closed form replaces an iterative
shooting solve by one backward pass of cumulative products, so the boundary loss is exact and differentiable
(cf.\ the controllability Gramian in~\cite{kalman1960,kirk2004}).

\begin{remark}[What the boundary formulation does and does not add]
	$J^\star$ is a Gramian-weighted squared end-point error. The BVP formulation therefore does not add information about the
	end point beyond the label $r$ itself; it contributes (i) an interpretable two-point trajectory
	$s^\star(\tau)=s_{\rm ref}+e^\star$ and costate $\lambda(\tau)$ for the training trials, and (ii) a regulariser that
	penalises signal-driven dynamics that need large corrective control. The additional \emph{information} comes from the
	observation of the end boundary in sEMG space, $y^\post$ (next subsection).
\end{remark}

\subsection{Post-activity sEMG as an end-boundary observation}
At the end boundary we also observe the sEMG recorded during the maximal contraction, summarised as
$y^\post\in\R^4$: the log-ratio of the post- to the pre-MVC RMS and median frequency, per channel. We assume this change is
an affine function of the capacity lost,
\begin{equation}
	\hat y^\post=W\,(1-\hat s_T)+b,\qquad W\in\R^{4\times1},\; b\in\R^4 .
\end{equation}
The head is trained jointly with the dynamics, so its gradient shapes $g_\theta$ through $\hat s_T$. It is never evaluated
at test time.

\subsection{Training objective}
For a training trial with free-end prediction $\hat r=\hat s_T$ the loss is
\begin{equation}
	\mathcal L=\underbrace{\ell_H\big(\hat r-r\big)}_{\text{end-point (Huber, relative to }\MVC_\pre)}
	+\lambda_{b}\underbrace{\frac{(r-\hat r)^2}{2G_d}}_{J^\star}
	+\lambda_{y}\,\ell_H\big(\hat y^\post-y^\post\big)
	+\lambda_{g}\sum_k\tau_k\,g_k^2 ,
	\label{eq:loss}
\end{equation}
where $\ell_H$ is the Huber loss~\cite{huber1964} (threshold $0.05$ on the ratio). The Huber end-point term matches the
evaluation metric (relative absolute error) and limits the influence of a few extreme trials. The last term penalises the
drift magnitude (a smoothness/energy prior), with $\lambda_g=0.01$. The weights $\lambda_b$ and $\lambda_y$ are
hyper-parameters selected on inner validation folds (grid $\{0.03,0.1,0.3\}$).

\subsection{Inference and leakage control}
\label{sec:inference}
At test time the end boundary is unknown. The terminal condition is free and there is no terminal cost, so the
transversality condition of Pontryagin's principle gives $\lambda(T_\tau)=0$; by~\eqref{eq:pmp} $\lambda\equiv0$ and
$u^\star\equiv0$. The prediction is therefore the forward free solution:
\begin{equation}
	\hat r=a_\ell+e_{K+1}\quad\text{with}\quad e_{k+1}=\varphi_ke_k+B_kg_\theta(x_k,y^\pre),\; e_1=0 .
\end{equation}
Algorithm~\ref{alg:pbn} summarises training and inference. In the implementation, the terminal quantities $(r,y^\post)$
are read \emph{only} in training mode (the code path that computes $\mathcal L$); in evaluation mode the model never
accesses them. We verified numerically that, with the model in either mode, multiplying the batch's ratio and
post-MVC fields by a constant and shifting $y^\post$ leaves the returned prediction bit-identical, and that the
two-point solution reproduces the target end boundary and the closed-form cost of Eq.~\eqref{eq:disc-sol} to numerical precision.

\begin{algorithm}[t]
	\caption{Training and inference of the Pontryagin boundary-value network (\PBN{}).}
	\label{alg:pbn}
	\begin{algorithmic}[1]
		\Require Token features $x_{1:K}$, durations $\Delta_{1:K}$, intensity $\ell$, pre-boundary $y^\pre$, anchors $a_\ell$
		\Statex \textbf{Free-end forward pass (training and test)}
		\State $\varphi_k\gets e^{-\kappa\Delta_k/T_0}$,\; $B_k\gets(1-\varphi_k)/\kappa$,\; $g_k\gets g_\theta(x_k,y^\pre)$
		\State $e_1\gets0$;\; \textbf{for} $k=1..K$: $e_{k+1}\gets\varphi_ke_k+B_kg_k$
		\State $\hat r\gets a_\ell+e_{K+1}$;\quad $\widehat{\MVC}_\post\gets\hat r\,\MVC_\pre$
		\Statex \textbf{Boundary terms (training only)}
		\State $c_k\gets B_k\prod_{j>k}\varphi_j$;\; $G_d\gets\sum_kc_k^2/\tau_k$;\; $\mathrm{gap}\gets r-\hat r$
		\State $J^\star\gets\mathrm{gap}^2/(2G_d)$;\quad $\hat y^\post\gets W(1-\hat r)+b$
		\State $\mathcal L\gets\ell_H(\hat r-r)+\lambda_bJ^\star+\lambda_y\ell_H(\hat y^\post-y^\post)+\lambda_g\sum_k\tau_kg_k^2$
		\State update $\theta,W,b,\delta$ with AdamW~\cite{loshchilov2019adamw}
		\Statex \textbf{Optional (analysis only):} $u^\star_k\gets\mathrm{gap}\,c_k/(G_d\tau_k)$ and re-run line 2 with $g_k+u_k^\star$ to obtain $s^\star(\tau)$.
	\end{algorithmic}
\end{algorithm}

\subsection{Architecture and data flow}
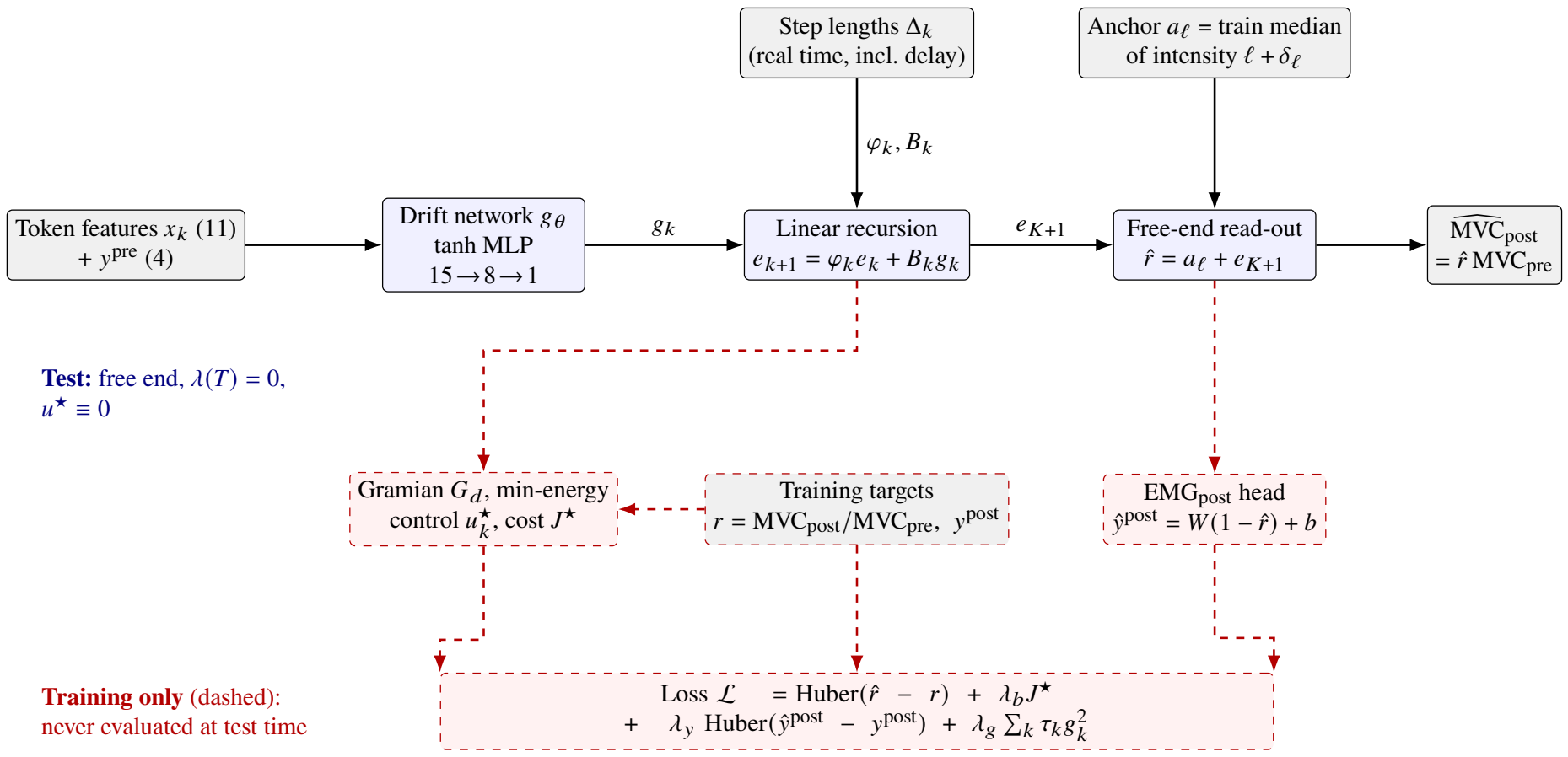
\begin{figure}[t]
	\centering
	\resizebox{\linewidth}{!}{%
		\begin{tikzpicture}[
			font=\small,
			box/.style={draw,rounded corners=2pt,align=center,minimum height=9mm,minimum width=26mm,fill=blue!6},
			inp/.style={draw,rounded corners=2pt,align=center,minimum height=9mm,fill=gray!12},
			trn/.style={draw=red!70!black,dashed,rounded corners=2pt,align=center,minimum height=9mm,fill=red!5},
			arr/.style={-{Latex[length=2.2mm]},thick},
			tarr/.style={-{Latex[length=2.2mm]},thick,dashed,red!70!black}]
			\node[inp] (x) at (0,0) {Token features $x_k$ (11)\\ $+\;y^{\rm pre}$ (4)};
			\node[box] (g) at (4.6,0) {Drift network $g_\theta$\\ tanh MLP\\ $15\!\to\!8\!\to\!1$};
			\node[box] (rec) at (9.4,0) {Linear recursion\\ $e_{k+1}=\varphi_k e_k+B_k g_k$};
			\node[box] (out) at (14.0,0) {Free-end read-out\\ $\hat r=a_\ell+e_{K+1}$};
			\node[inp] (pred) at (17.6,0) {$\widehat{\MVC}_{\rm post}$\\ $=\hat r\,\MVC_{\rm pre}$};
			\draw[arr] (x)--(g); \draw[arr] (g)--node[above]{$g_k$}(rec); \draw[arr] (rec)--node[above]{$e_{K+1}$}(out); \draw[arr] (out)--(pred);
			\node[inp] (dt) at (9.4,2.6) {Step lengths $\Delta_k$\\ (real time, incl.\ delay)};
			\node[inp] (anc) at (14.0,2.6) {Anchor $a_\ell$ = train median\\ of intensity $\ell$ $+\,\delta_\ell$};
			\draw[arr] (dt)--node[right]{$\varphi_k,B_k$}(rec); \draw[arr] (anc)--(out);
			\node[inp,dashed,draw=red!70!black] (tgt) at (9.4,-3.4) {Training targets\\ $r=\MVC_{\rm post}/\MVC_{\rm pre}$,\; $y^{\rm post}$};
			\node[trn] (gram) at (4.6,-3.4) {Gramian $G_d$, min-energy\\ control $u^\star_k$, cost $J^\star$};
			\node[trn] (head) at (14.0,-3.4) {EMG$_{\rm post}$ head\\ $\hat y^{\rm post}=W(1-\hat r)+b$};
			\node[trn,text width=10.5cm] (loss) at (9.4,-6.0) {Loss $\mathcal L=$ Huber$(\hat r-r)+\lambda_b J^\star$\\ $+\;\lambda_y$ Huber$(\hat y^{\rm post}-y^{\rm post})+\lambda_g\sum_k\tau_k g_k^2$};
			\draw[tarr] (tgt)--(gram); \draw[tarr] (out.south)--++(0,-0.9)-|(head.north);
			\draw[tarr] (rec.south)--++(0,-0.9)-|(gram.north);
			\draw[tarr] (gram.south)--++(0,-1.2)-|(loss.north west); \draw[tarr] (head.south)--++(0,-1.2)-|(loss.north east);
			\draw[tarr] (tgt.south)--(loss.north);
			\node[red!70!black,font=\footnotesize,align=left,anchor=west] at (-1.2,-6.0) {\textbf{Training only} (dashed):\\ never evaluated at test time};
			\node[blue!50!black,font=\footnotesize,align=left,anchor=west] at (-1.2,-1.9) {\textbf{Test:} free end, $\lambda(T)=0$,\\ $u^\star\equiv0$};
	\end{tikzpicture}}
	\caption{Architecture of the Pontryagin boundary-value network. The solid path is the whole predictor (148 parameters in total,
		including the training-only EMG head). Dashed red blocks implement the two-point boundary problem and the end-boundary
		observation; they are used only to compute the training loss.}
	\label{fig:arch}
\end{figure}

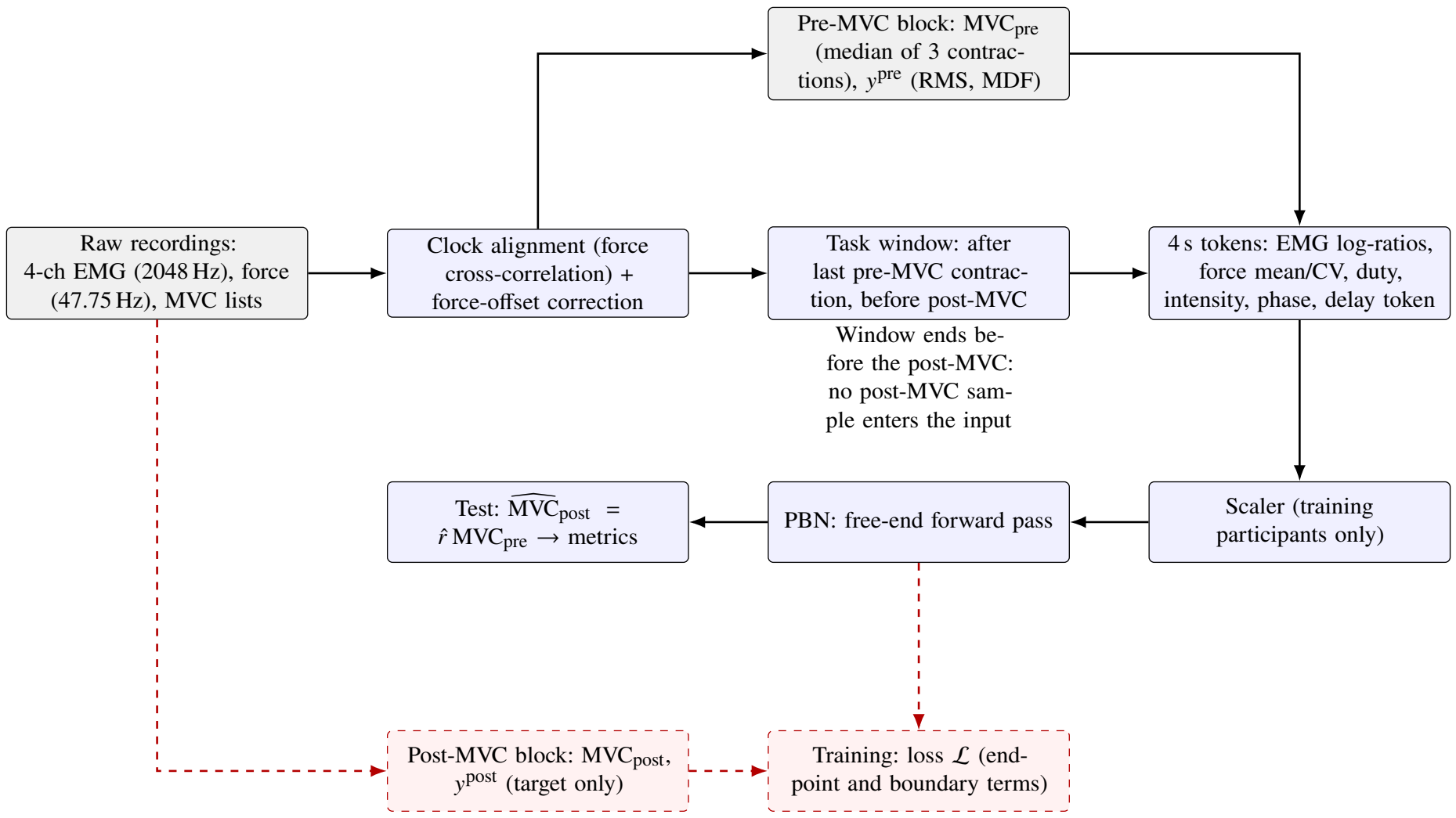
\begin{figure}[t]
	\centering
	\resizebox{\linewidth}{!}{%
		\begin{tikzpicture}[
			font=\small,
			box/.style={draw,rounded corners=2pt,align=center,minimum height=11mm,text width=39mm,fill=blue!6},
			raw/.style={draw,rounded corners=2pt,align=center,minimum height=11mm,text width=39mm,fill=gray!12},
			tr/.style={draw=red!70!black,dashed,rounded corners=2pt,align=center,minimum height=11mm,text width=39mm,fill=red!5},
			arr/.style={-{Latex[length=2.2mm]},thick},
			tarr/.style={-{Latex[length=2.2mm]},thick,dashed,red!70!black}]
			\node[raw] (raw) at (0,0) {Raw recordings:\\ 4-ch EMG (2048\,Hz), force (47.75\,Hz), MVC lists};
			\node[box] (al) at (5.2,0) {Clock alignment (force cross-correlation) + force-offset correction};
			\node[box] (win) at (10.4,0) {Task window: after last pre-MVC contraction, before post-MVC};
			\node[box] (tok) at (15.6,0) {4\,s tokens: EMG log-ratios, force mean/CV, duty, intensity, phase, delay token};
			\node[box] (sc) at (15.6,-3.4) {Scaler (training participants only)};
			\node[box] (mod) at (10.4,-3.4) {\PBN{}: free-end forward pass};
			\node[box] (pred) at (5.2,-3.4) {Test: $\widehat{\MVC}_{\rm post}=\hat r\,\MVC_{\rm pre}$ $\to$ metrics};
			\node[raw] (pre) at (10.4,3.0) {Pre-MVC block: $\MVC_{\rm pre}$ (median of 3 contractions), $y^{\rm pre}$ (RMS, MDF)};
			\node[tr] (post) at (5.2,-6.8) {Post-MVC block: $\MVC_{\rm post}$, $y^{\rm post}$ (target only)};
			\node[tr] (lossn) at (10.4,-6.8) {Training: loss $\mathcal L$ (end-point and boundary terms)};
			\draw[arr] (raw)--(al); \draw[arr] (al)--(win); \draw[arr] (win)--(tok);
			\draw[arr] (tok)--(sc); \draw[arr] (sc)--(mod); \draw[arr] (mod)--(pred);
			\draw[arr] (al.north)|-(pre.west);
			\draw[arr] (pre.east)-|(tok.north);
			\draw[tarr] (raw.south)|-(post.west);
			\draw[tarr] (post)--(lossn);
			\draw[tarr] (mod)--(lossn);
			\node[font=\footnotesize,align=center,text width=40mm] at (10.4,-1.45) {Window ends before the post-MVC:\\ no post-MVC sample enters the input};
	\end{tikzpicture}}
	\caption{Data flow. The window used as model input ends before the post-activity MVC. $\MVC_{\rm post}$ and the post-MVC
		sEMG are routed only to the training loss (dashed). All normalisation statistics are fitted on training participants.}
	\label{fig:flow}
\end{figure}

\begin{figure}[t]
	\centering
	\begin{tikzpicture}[font=\small,x=1cm,y=1cm]
		\draw[-{Latex}] (0,0)--(10.4,0) node[right]{$\tau$};
		\draw[-{Latex}] (0,0)--(0,5) node[above]{capacity $s(\tau)=\MVC/\MVC_{\rm pre}$};
		\draw[dotted] (0,4.4)--(9.5,4.4); \node[left] at (0,4.4) {1};
		\draw[gray,thick] (0,4.4)--(9.5,2.9) node[pos=0.55,above right,font=\footnotesize] {$s_{\rm ref}$};
		\draw[blue!60!black,very thick] (0,4.4) .. controls (3,4.0) and (6,3.5) .. (9.5,3.55) node[right] {$\hat r$ (test prediction)};
		\draw[red!70!black,very thick,dashed] (0,4.4) .. controls (3,3.7) and (6,2.8) .. (9.5,2.2) node[right] {$s^\star$ (training; reaches $r$)};
		\fill[red!70!black] (9.5,2.2) circle (2pt); \fill[blue!60!black] (9.5,3.55) circle (2pt); \fill (0,4.4) circle (2pt);
		\draw[{Latex}-{Latex}] (9.1,2.2)--(9.1,3.55); \node[left,font=\footnotesize] at (9.1,2.9) {gap};
		\node[below,font=\footnotesize,align=center] at (0,-0.1) {pre-MVC\\ $s(0)=1$};
		\node[below,font=\footnotesize,align=center] at (9.5,-0.1) {post-MVC\\ $\tau=T_\tau$};
	\end{tikzpicture}
	\caption{Boundary-value view for one training trial. The free solution driven by sEMG and load (blue) misses the measured end
		boundary $r$; the minimum-energy control of Proposition~\ref{prop:bvp} closes the gap (red, dashed). The grey line is the
		reference path towards the intensity anchor $a_\ell$. At test time only the blue path exists, and the predicted end value is read from it.}
	\label{fig:concept}
\end{figure}
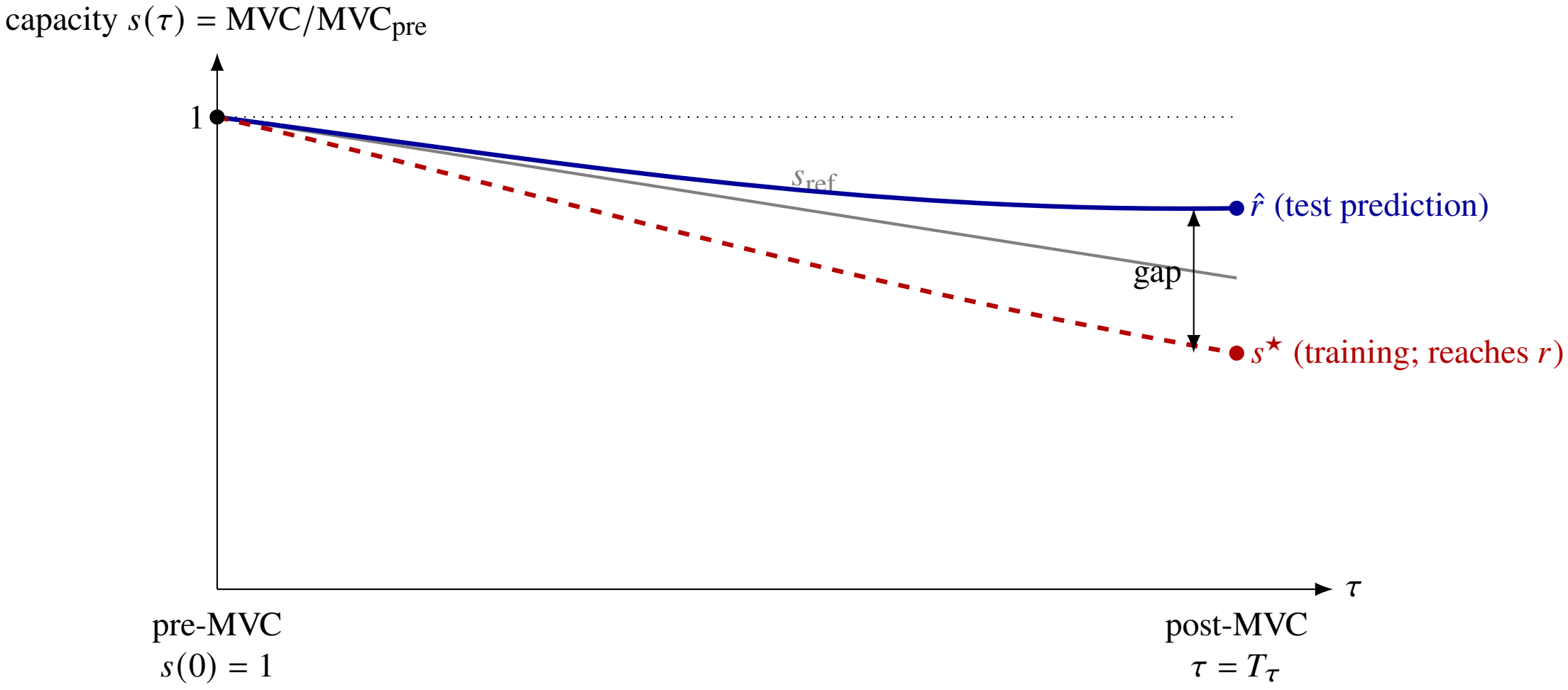

Figure~\ref{fig:arch} shows the network; Figure~\ref{fig:flow} shows the data flow from raw recordings to training and
test. Figure~\ref{fig:concept} illustrates the training-time two-point solution versus the test-time free solution.

\subsection{Implementation details}
\label{sec:impl}
\sloppy
\paragraph{Inputs.} Per 4\,s token $x_k\in\R^{11}$: for each of two EMG channels, $\log(\mathrm{RMS}/\mathrm{RMS}_{\rm MVC})$,
$\log(\mathrm{RMS}/\mathrm{RMS}_{\rm start})$ and $\log(\mathrm{MDF}/\mathrm{MDF}_{\rm start})$ (6 features), mean contraction force
relative to $\MVC_\pre$ and its coefficient of variation (2), duty (fraction of the token spent contracting), planned intensity
and normalised phase (3). Features are held through rest intervals. A final \emph{delay token} of measured duration (time
between the last task contraction and the start of the post-activity MVC) lets the dynamics evolve over the delay. The
pre-boundary vector $y^\pre\in\R^4$ holds $\log\mathrm{RMS}$ and $\log\mathrm{MDF}$ at the pre-MVC for the two channels.

\paragraph{Parameters.} $g_\theta$: $15\!\to\!8\!\to\!1$ ($137$ parameters); three anchor offsets $\delta_\ell$; EMG head
($8$). In total $148$ parameters, against $2{,}977$ for the MLP and up to $76{,}609$ for the TCN
(Table~\ref{tab:overall}). The time constant $\kappa$ is fixed per fit (not learned) so that the Gramian cost cannot be
reduced by changing the dynamics.

\paragraph{Optimisation.} AdamW~\cite{loshchilov2019adamw}, early stopping on inner validation nMAE, batch size 8--12. The
anchors $a_\ell$ are set from the median training ratio of each intensity class \emph{inside each training fold}; weight
decay acts on the offsets $\delta_\ell$ and thus shrinks towards that median.

\fussy
\section{Experiments}
\label{sec:experiments}

\subsection{The Oxford motor-fatigue dataset}
We use the public Oxford motor-fatigue dataset~\cite{knorz2025data}, comprising 30 healthy right-handed adults who each completed three
9-min intermittent handgrip-fatigue tasks at 5\,\%, 50\,\% and 75\,\% of baseline MVC, in counterbalanced order and separated by
20-min recovery periods~\cite{knorz2025handgrip}. Each task consisted of 1-s contractions alternating with 1-s relaxation.
Dynamometer force was recorded at 47.75\,Hz and bilateral forearm sEMG at 2048\,Hz. Each round included three pre-task MVC
contractions and one post-task MVC contraction.

The prediction target is the trial-level ratio $r=\MVC_\post/\MVC_\pre$, yielding 90 trials balanced across the three
intensities. We calculate each MVC from the mean of the highest 5\,\% of force samples in the corresponding contraction;
this differs slightly from the statistic used in the original publication. Two of the four EMG channels (those associated
with the grip contractions) and dynamometer force are used as task inputs. Observed ratios range from 0.03 to 1.48
(mean 0.87); all 90 trials, including two likely recording or segmentation failures, are retained.

\subsection{Pre-processing and leakage control}
The raw recordings include pre- and post-task MVC contractions, so the input stream is restricted to the interval after the
last pre-task contraction and ending at the last task contraction. MVC and recording clocks are aligned by cross-correlation
of dynamometer force (required correlation $>0.9$), and the force offset is removed. sEMG is DC-corrected, band-pass filtered
(20--450\,Hz), and notch-filtered at 50\,Hz and its first three harmonics. RMS and median frequency are computed over
contraction samples in 4-s tokens. All normalisation statistics and intensity anchors are fitted using training participants
within each fold. Post-task MVC and post-task sEMG are excluded from the input sequence; post-task sEMG is used only as a
training target for the auxiliary end-boundary head. Planned task intensity is available before task onset.

\subsection{Evaluation protocol}
We use three participant-held-out outer folds (10 participants per fold), keeping all three trials from each participant in
one fold. Hyper-parameters are selected by three-fold participant-grouped inner validation over eight candidate
configurations. Learned methods use five random seeds, whose trial predictions are averaged; the intensity baseline is
deterministic. The primary metric is normalised MAE, defined as
$\mathrm{nMAE}=N^{-1}\sum_i|\widehat{\MVC}_{\post,i}-\MVC_{\post,i}|/\MVC_{\pre,i}$.
We also report MAE, RMSE, Pearson correlation and $R^2$ of the capacity ratio. Statistical comparisons use participant-level
mean errors, 2,000-resample percentile bootstrap intervals, Wilcoxon signed-rank tests and Holm correction.

Baselines comprise an intensity-conditioned training-fold median, a population three-compartment controller (3CC) model
~\cite{xia2008,freylaw2012}, and direct sequence-to-ratio MLP, LSTM~\cite{hochreiter1997}, TCN~\cite{bai2018tcn} and
Transformer~\cite{vaswani2017} models. All methods use the same input sequences, participant folds and inner-validation
procedure.

\subsection{Results}
\label{sec:results}

\paragraph{Overall performance.} Table~\ref{tab:overall} shows that \PBN{} achieves the lowest error (13.44\,\% nMAE and
7.49\,N MAE), followed by the intensity-conditioned mean (14.36\,\%). The population 3CC and neural sequence baselines
achieve 16.23--19.06\,\% nMAE. The improvement over the intensity baseline is 0.91 percentage points (6.4\,\% relative),
while the higher correlation for \PBN{} ($r=0.455$ vs. 0.357) suggests that its predictions capture some trial-level
variation beyond the intensity-class mean. Nevertheless, explained variance remains modest. Participant-level comparisons
(Table~\ref{tab:paired}) show statistically supported improvements over the population 3CC and neural baselines. Against
the intensity baseline, the bootstrap interval includes zero despite a Wilcoxon $p$-value of 0.029; this advantage should
therefore be interpreted as suggestive rather than conclusive.

\begin{table}[t]
	\centering\small
	\caption{Cross-validated accuracy over the 90 held-out trials (30 participants, 3 outer folds, pooled predictions; nMAE shows mean $\pm$ SD over folds). Pearson $r$ and $R^2$ refer to the predicted capacity ratio.}
	\label{tab:overall}
	\resizebox{\linewidth}{!}{\begin{tabular}{lrcrrrrr}
			\toprule
			Method & Params & nMAE (\%) & MAE (N) & RMSE (N) & Bias (N) & Pearson $r$ & $R^2$ \\
			\midrule
			\PBN{} (proposed) & 148 & \textbf{13.44} $\pm$ 3.44 & 7.49 & 11.70 & 1.24 & 0.455 & 0.203 \\
			\texttt{intensity\_mean} & 3 & 14.36 $\pm$ 3.01 & 8.02 & 12.31 & 1.37 & 0.357 & 0.126 \\
			\texttt{pop\_3ccr} & 1\,064 & 16.23 $\pm$ 2.10 & 9.26 & 13.51 & 1.05 & $-$0.088 & $-$0.032 \\
			\texttt{mlp\_direct} & 2\,977 & 17.93 $\pm$ 5.18 & 9.87 & 13.17 & 1.28 & 0.299 & $-$0.108 \\
			\texttt{lstm\_direct} & 64\,897 & 18.65 $\pm$ 4.96 & 10.48 & 14.19 & $-$0.64 & 0.219 & $-$0.204 \\
			\texttt{tcn\_direct} & 76\,609 & 19.06 $\pm$ 6.56 & 10.51 & 14.18 & 2.60 & 0.186 & $-$0.282 \\
			\texttt{transformer\_direct} & 11\,489 & 17.56 $\pm$ 5.72 & 9.80 & 13.17 & 0.55 & 0.264 & $-$0.055 \\
			\bottomrule
	\end{tabular}}
\end{table}

\begin{table}[t]
	\centering\small
	\caption{\PBN{} against each other method, paired over the 30 participants. Difference = nMAE(\PBN{}) $-$ nMAE(comparator) in percentage points (negative favours \PBN{}); interval: participant bootstrap; $p$: Wilcoxon signed-rank, Holm-adjusted over the six comparisons.}
	\label{tab:paired}
	\begin{tabular}{lcccrc}
		\toprule
		Comparator & Difference & 95\,\% interval & $p$ & $p_{\rm Holm}$ & \PBN{} better for \\
		\midrule
		\texttt{intensity\_mean} & $-0.91$ & $[-2.23,\,0.40]$ & 0.0293 & 0.0293 & 77\,\% \\
		\texttt{pop\_3ccr} & $-2.79$ & $[-4.16,\,-1.44]$ & 0.0015 & 0.0087 & 70\,\% \\
		\texttt{mlp\_direct} & $-4.49$ & $[-8.05,\,-1.47]$ & 0.0113 & 0.0226 & 73\,\% \\
		\texttt{lstm\_direct} & $-5.21$ & $[-8.50,\,-2.12]$ & 0.0037 & 0.0150 & 70\,\% \\
		\texttt{tcn\_direct} & $-5.62$ & $[-9.75,\,-2.22]$ & 0.0037 & 0.0150 & 70\,\% \\
		\texttt{transformer\_direct} & $-4.12$ & $[-6.75,\,-1.79]$ & 0.0022 & 0.0109 & 70\,\% \\
		\bottomrule
	\end{tabular}
\end{table}

\paragraph{Performance by intensity.} Table~\ref{tab:intensity} indicates that the largest point-estimate improvement over
the intensity baseline occurs at 75\,\% MVC (13.98 vs. 16.09\,\% nMAE), with a smaller difference at 50\,\% MVC
(12.27 vs. 13.18\,\%). At 5\,\% MVC, where little fatigue is expected, the intensity baseline performs slightly better
(13.79 vs. 14.08\,\%). None of the within-intensity comparisons against the intensity baseline is statistically significant
after correction; these results are therefore descriptive and should not be interpreted as establishing intensity-specific
superiority.

\begin{table}[t]
	\centering\small
	\caption{nMAE (\%) by task intensity with participant-bootstrap 95\,\% intervals (30 trials per intensity); best per column in bold.}
	\label{tab:intensity}
	\begin{tabular}{llll}
		\toprule
		Method & 5\,\% MVC & 50\,\% MVC & 75\,\% MVC \\
		\midrule
		\PBN{} (proposed) & 14.08 [10.0, 18.7] & \textbf{12.27} [7.5, 18.3] & \textbf{13.98} [8.5, 20.6] \\
		\texttt{intensity\_mean} & \textbf{13.79} [9.6, 18.5] & 13.18 [8.8, 18.8] & 16.09 [10.1, 23.3] \\
		\texttt{pop\_3ccr} & 17.52 [13.0, 22.7] & 14.63 [9.7, 20.6] & 16.55 [10.4, 23.9] \\
		\texttt{mlp\_direct} & 16.84 [12.8, 21.5] & 18.90 [13.4, 24.9] & 18.06 [12.2, 24.9] \\
		\texttt{lstm\_direct} & 17.56 [12.3, 23.4] & 18.30 [13.6, 23.7] & 20.10 [14.0, 27.1] \\
		\texttt{tcn\_direct} & 19.15 [14.2, 24.6] & 17.24 [12.0, 23.2] & 20.80 [14.4, 28.2] \\
		\texttt{transformer\_direct} & 17.18 [12.5, 22.3] & 16.40 [11.9, 21.7] & 19.11 [13.8, 25.6] \\
		\bottomrule
	\end{tabular}
\end{table}

\begin{figure}[t]
	\centering
	\includegraphics[width=\linewidth]{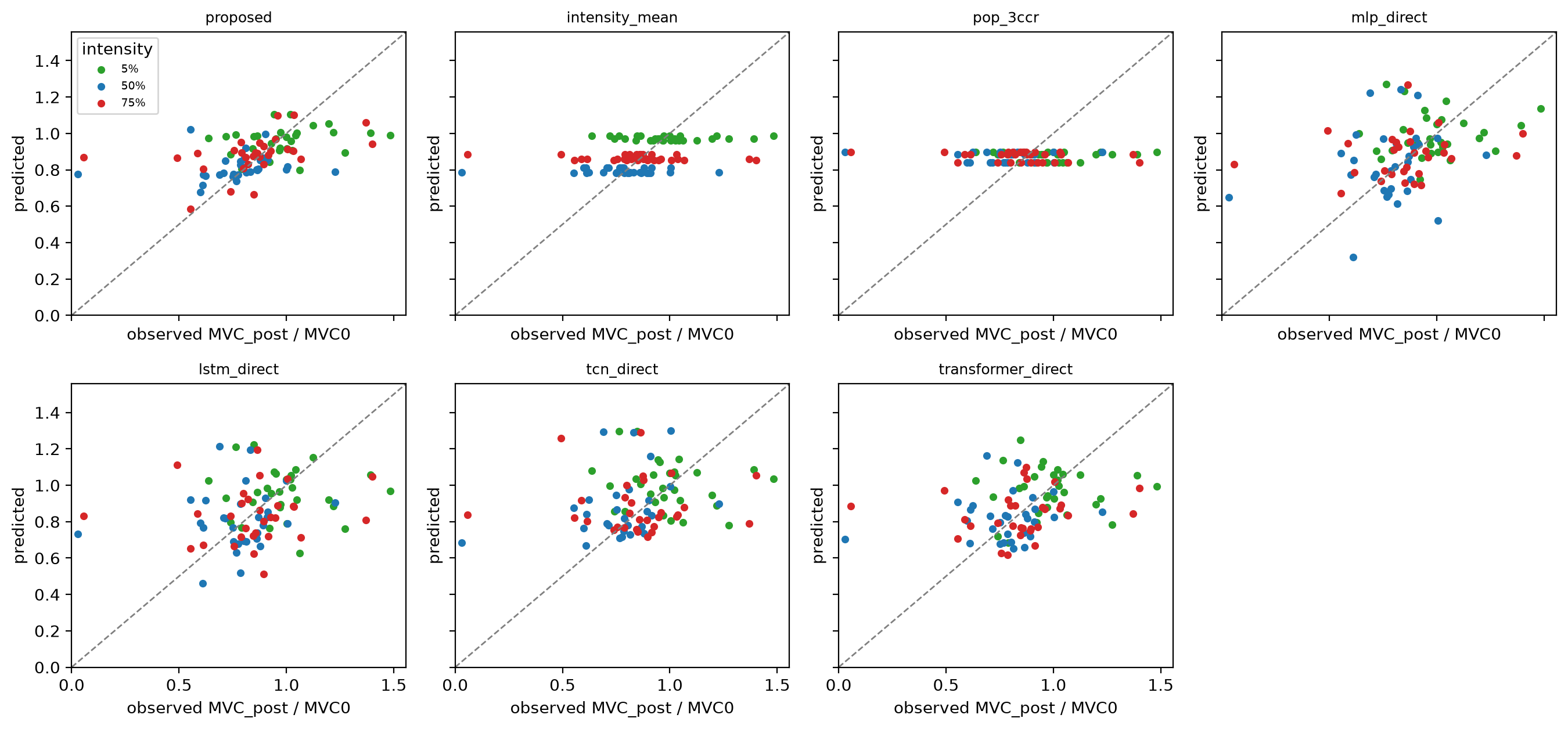}
	\caption{Predicted against observed capacity ratio $\MVC_{\rm post}/\MVC_{\rm pre}$ for each method (colour: intensity). The dashed line is perfect agreement.}
	\label{fig:pred}
\end{figure}

\paragraph{Prediction agreement.} Figure~\ref{fig:pred} compares predicted and observed capacity ratios. The intensity
baseline and population 3CC produce intensity-dependent bands, whereas \PBN{} yields within-band variation associated with
the task signals. Its calibration slope is 0.996 (intercept $-0.010$), with mean bias of $+1.2$\,N (Table~\ref{tab:overall}).

\subsection{Ablations}
\label{sec:ablation}
We compare the full \PBN{} with two variants of the same 148-parameter network, using the same folds and seeds:
\textbf{no EMG$_{\rm post}$ head} ($\lambda_y=0$), which retains the Gramian boundary cost, and \textbf{end-point loss only}
($\lambda_y=\lambda_b=0$), which retains the Huber endpoint loss and drift penalty but removes the boundary cost and
post-activity EMG head. Both variants reuse the hyper-parameters selected for the full model; their epoch counts are
selected separately by inner validation.

\begin{table}[t]
	\centering\small
	\caption{Ablation of the boundary terms: pooled held-out results over the 90 trials (best value of each error column in bold). All variants have 148 parameters. Seed SD: standard deviation of nMAE over five seeds; fit time in this run.}
	\label{tab:abl-overall}
	\resizebox{\linewidth}{!}{\begin{tabular}{lrrrrrrrrr}
			\toprule
			Variant & nMAE (\%) & nRMSE (\%) & MAE (N) & RMSE (N) & Pearson $r$ & $R^2$ & Calib.\ slope & Seed SD & Fit (s) \\
			\midrule
			Full \PBN{} & \textbf{13.44} & 20.26 & \textbf{7.49} & \textbf{11.70} & 0.455 & 0.203 & 0.996 & 0.31 & 0.60 \\
			No EMG$_{\rm post}$ head & 13.55 & \textbf{20.23} & 7.56 & 11.71 & 0.458 & 0.205 & 1.029 & 0.14 & 0.34 \\
			End-point loss only & 13.66 & 20.40 & 7.62 & 11.82 & 0.443 & 0.192 & 1.027 & 0.17 & 0.31 \\
			\bottomrule
	\end{tabular}}
\end{table}

The variants have very similar performance: nMAE is 13.44\,\% for the full model, 13.55\,\% without the post-activity
EMG head, and 13.66\,\% for the endpoint-loss-only variant. The largest difference is 0.22 percentage points, comparable
to seed variability, and the participant-level intervals for the full-model comparisons include zero (the paired results
are not tabulated for brevity). Thus, these experiments establish that most of the observed gain may arise from intensity anchoring, stable low-dimensional dynamics and the signal-driven drift while the contribution of boundary conditions is very small. The boundary formulation should consequently be viewed as a principled mechanism for imposing and interpreting endpoint constraints, rather than as a demonstrated source of the accuracy gain. 

\section{Conclusion}
This study investigated whether structured, low-dimensional capacity modelling can improve post-activity MVC prediction and whether a
Pontryagin boundary value formulation provides additional value. For the first question, the overall comparison shows that the proposed
148-parameter model achieves lower nMAE than the analytical model (3CC) and the MLP, LSTM, TCN and Transformer baselines. Its advantage over the intensity-conditioned mean is smaller and not conclusive, so the results provide encouraging but not definitive evidence that signal-driven capacity dynamics capture trial-level variation beyond task intensity. For the second question, the ablation study shows only small performance differences between the full model and its variants. It therefore does not establish a clear predictive benefit from the boundary terms, although the Pontryagin formulation provides a principled way to impose and interpret endpoint constraints on the latent capacity trajectory.

Several limitations qualify these findings. The evaluation uses 30 participants performing one handgrip protocol, and the model and
pipeline were refined while inspecting the same three participant folds; independent validation on a larger cohort is needed. MVC
measurements are effort-dependent and imperfectly repeatable, and intermediate MVC measurements are unavailable, so the inferred
capacity trajectory and costate are not directly validated physiological quantities. Finally, the use of two EMG channels and a single
task limits conclusions about transfer to other muscles, dynamic activities and clinical populations. The results should not be
interpreted as showing that sEMG directly measures remaining capacity. Future works should include independent cohorts, additional protocols and intermediate capacity measurements as well hybrid models, for example, incorporating an analytical model as a population level anchor and PBN estimating the trial/participant level variation.

\paragraph{Data and code.} The dataset is available at \url{https://doi.org/10.60964/rnd-rtyw-9w81}~\cite{knorz2025data}.

\begin{credits}
\subsubsection{\discintname}
The authors declare that they have no known competing financial or personal interests that could have appeared to influence the work reported in this paper.
\end{credits}
%
%
%
 \bibliographystyle{splncs04}
 \bibliography{mybibliography_revised}

\end{document}